\RequirePackage{silence}
\documentclass[runningheads,orivec]{llncs}
\usepackage[T1]{fontenc}
\usepackage{amsmath}
\usepackage{newtxtext}
\usepackage[varvw]{newtxmath}
\usepackage{graphicx,booktabs,tabularx,array}
\usepackage[table]{xcolor}

\definecolor{oursbg}{RGB}{235,243,252}    
\definecolor{secbg}{RGB}{242,244,247}     
\definecolor{bestclr}{RGB}{12,68,132}     
\definecolor{sdgray}{RGB}{115,120,128}    

\newcolumntype{C}{>{\centering\arraybackslash}X}
\newcolumntype{O}{>{\columncolor{oursbg}\centering\arraybackslash}X}
\definecolor{gainclr}{RGB}{16,110,74}     
\newcolumntype{R}{>{\raggedleft\arraybackslash}X}
\newcolumntype{Q}{>{\columncolor{oursbg}\raggedleft\arraybackslash}X}
\usepackage[colorlinks=true,citecolor=blue,urlcolor=black]{hyperref}
\hypersetup{
    pdftitle={Solving 3D Brain MRI Tasks Out of the Box with a Frozen Multimodal Language Model},
    pdfauthor={Shuting Xu, Weidong Guo, Yangyang Li, Bingyan Li,
    Meng Wang, Lei Liu, Shijing Chen, Hao Zhang, Yaou Liu,
    Yi Guo, Yuanyuan Wang, Zeju Li}
}

\renewcommand{\lastandname}{\unskip,}

\begin{document}

\title{Solving 3D Brain MRI Tasks Out of the Box with a Frozen Multimodal Language Model}

\titlerunning{Zero-Shot 3D Brain MRI Analysis with GPT}

\author{
Shuting Xu\inst{1} \and
Weidong Guo\inst{1} \and
Yangyang Li\inst{2,3} \and
Bingyan Li\inst{1} \and
Meng Wang\inst{1} \and
Lei Liu\inst{1} \and
Shijing Chen\inst{1} \and
Hao Zhang\inst{1} \and
Yaou Liu\inst{2,3} \and
Yi Guo\inst{1} \and
Yuanyuan Wang\inst{1} \and
Zeju Li\inst{1}
}

\authorrunning{S. Xu et al.}

\institute{
\textsuperscript{1}College of Biomedical Engineering, Fudan University, Shanghai, China
\quad
\textsuperscript{2}Department of Radiology, Beijing Tiantan Hospital,
Capital Medical University, Beijing, China
\quad
\textsuperscript{3}China National Clinical Research Center for
Neurological Diseases, Beijing, China
}

\maketitle

\raggedbottom

\begin{abstract}
We show that a frozen generalist multimodal language model (e.g., GPT) can solve 3D brain MRI segmentation and classification out of the box, without task-specific training, labeled examples, or external medical predictors. Rather than predicting voxel maps or diagnoses directly from raw images, we give the model a 3D volume and a Python interpreter inside a simple offline sandbox, where it inspects 2D slices, writes and executes classical 3D image-processing code, and visually checks its outputs. In effect, it solves each scan by synthesizing a case-specific analysis program at test time. Across nine public brain MRI benchmarks, this zero-shot approach matches or outperforms four 3D MRI foundation models and supervised baselines on most tasks, and naturally adapts to an external postoperative glioma cohort lacking contrast-enhanced scans where fixed multi-sequence networks degrade. 
Analyzing the generated programs and errors reveals that fine-grained subregion classification can remain challenging even when targets are accurately localized, and motivates a simple adaptive controller that substantially cuts inference cost while preserving error recovery on difficult scans. 
More broadly, these findings point to an alternative paradigm for medical image analysis: using generalist models to revisit classical image processing on demand, rather than training specialist discriminative networks for every new task.
The code is publicly available at
\url{https://github.com/fdu-farm/Generalist-MRI}.

\end{abstract}

\section{Introduction}

For the past decade, 3D medical image computing has been synonymous with training discriminative neural networks on labeled datasets~\cite{isensee,chen2025cut}. Even recent foundation models follow this logic~\cite{ma,tak}, easing adaptation through large-scale pretraining yet still requiring curated labels or retraining whenever a clinic encounters a new pathology, an unfamiliar annotation convention, or an incomplete acquisition~\cite{moor,castro2020}. Before deep learning, imaging scientists solved new problems without large training sets by writing classical pipelines using thresholding, active contours, morphology, and graph cuts~\cite{pham2000,rueckert2019,otsu1979,xu1998,boykov2001}. These methods fell out of favor mainly because localizing targets and tuning parameters for every new clinical scan required constant human expertise.

Today, frozen multimodal large language models (MLLMs) combine broad radiological knowledge, visual reasoning, and strong programming ability~\cite{brown,tu,bai}. Tool-augmented agents and coding frameworks already show that such models can assist medical workflows by calling external specialist networks~\cite{yao,gupta,suris,fallahpour,huangseg,erdur}, drawing 2D contours~\cite{hamdi}, or building code from labeled training sets~\cite{cao}. Yet the prevailing view in medical imaging is that frozen generalist models act mainly as assistants or tool routers, and that standalone scripts written on the fly yield only rough baselines far behind 3D deep learning~\cite{strotzer}. Whether classical 3D programs synthesized at test time can rival trained specialist and foundation models out of the box still remains unclear.

In this work, we show that this assumption no longer holds. Given only a minimal offline sandbox containing a 3D brain MRI volume, 2D slice views, and a Python interpreter, and with no external neural predictors or training labels, a frozen GPT model achieves surprisingly strong zero-shot performance. We evaluate this approach across nine public brain MRI benchmarks spanning pediatric and adult brain tumors, ischemic stroke, white matter hyperintensities, hippocampal subregions, infant brain tissues, Alzheimer's disease, and glioma subtyping and grading. Across these diverse targets, the zero-shot programmatic solver matches or outperforms four 3D MRI foundation models and supervised baselines on most tasks. The contrast is even sharper under clinical protocol shift: on an external postoperative glioma cohort with newly curated masks lacking contrast-enhanced T1, fixed multi-sequence networks degrade, whereas the frozen model naturally writes tailored code for the three available MRI sequences.

That a frozen generalist model can perform this well immediately raises deeper scientific questions: how does it construct effective 3D pipelines across diverse clinical tasks, where does this programmatic approach still break down, and when is extra test-time computation actually worthwhile~\cite{madaan,huang,snell,qian}? Through program audits, controlled ablations, and failure decomposition, we uncover a clear picture. The solver relies on adaptive 3D computation for segmentation, dynamically combining classical primitives per case, but relies mostly on visual reasoning for classification. Our controlled ablations show that quantitative measurements selectively boost fine tissue delineation, prebuilt primitive libraries can match open-ended coding on simpler cases, and a few in-context examples resolve unfamiliar annotation conventions without weight updates. Moreover, failure decomposition reveals that accurate foreground localization can conceal substantial errors in fine-grained class assignment, and that unguided iterative refinement often wastes computation on satisfactory predictions. Building on these findings, we introduce a simple adaptive controller that decides case by case whether to inspect more slices, take measurements, revise code, or stop, offering a practical, compute-aware alternative to training dedicated discriminative networks for every new clinical 3D imaging task.

\section{Methods}

\begin{figure}[!htb]
\centering
\includegraphics[width=\linewidth]{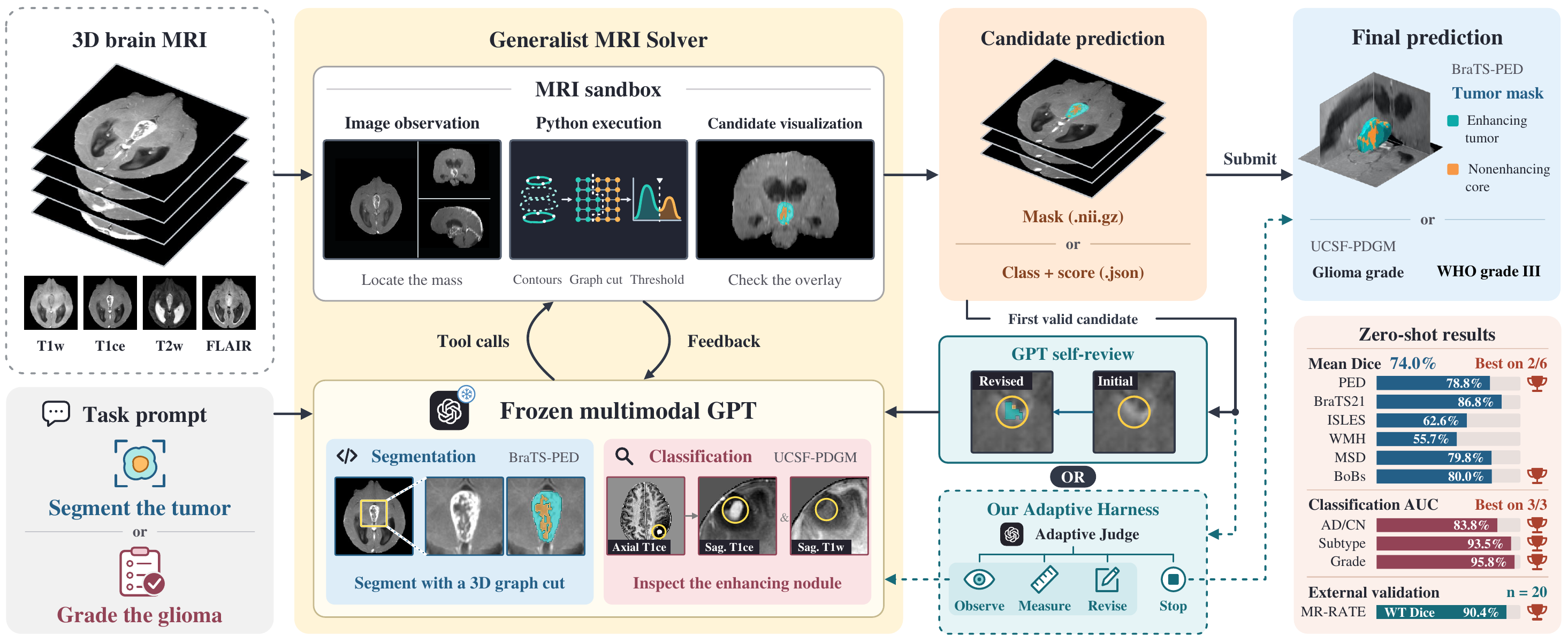}
\Description{The frozen model inspects a volume, executes code and reviews a candidate. Analysis of the resulting trajectories informs a controller that chooses to observe, measure, revise or stop.}
\caption{Framework overview. Given 3D MRI volumes and a task prompt (left), frozen multimodal GPT interacts with an offline sandbox for slice observation, Python execution of 3D primitives, and overlay checks (center). From the first valid candidate, inference proceeds via GPT self-review or our Adaptive Harness, where an Adaptive Judge chooses to observe, measure, revise, or stop to produce the final 3D mask or class prediction (right; bottom-right summarizes Table~\ref{tab:benchmark}).}
\label{fig:overview}
\end{figure}

\subsection{Generalist MRI Solver}

\noindent\textbf{Task formulation and offline sandbox.}\enspace
Each exam provides 3D MRI volumes and a natural-language prompt specifying the target, label definitions, and output format (a reference-aligned 3D NIfTI mask for segmentation, or a class label and score for classification). In zero-shot inference, GPT receives no training labels, reference cases, or external pretrained predictors, and operates inside an isolated, read-only workspace with no network access. The sandbox exposes three tools (Fig.~\ref{fig:overview}): \emph{Image observation} renders requested sequences, planes, and slices; \emph{Python execution} runs GPT-written code using classical image-processing libraries directly on the 3D volumes; and \emph{Candidate visualization} overlays predicted masks on source slices for visual inspection.

\noindent\textbf{Inference-time specialization.}\enspace
Guided by anatomical landmarks and sequence contrasts in 2D views, GPT writes and executes Python code on the full 3D volumes, inspects numerical outputs and candidate overlays, and iteratively refines its prediction. Across iterations, each script combines two adaptable parts: its \emph{algorithmic structure} (classical primitives such as thresholding, contour interpolation, or 3D graph cuts) and its \emph{case-specific parameters} (regions of interest, intensity thresholds, and spatial constraints). Adjusting a threshold tunes parameters within one pipeline, whereas introducing a graph cut alters the algorithmic structure itself. We call this per-case adaptation of pipeline structure and parameters under frozen weights \emph{inference-time specialization}.

\subsection{Mechanistic Analysis}

\noindent\textbf{Program-trace audits and controlled ablations.}\enspace
For each case, we record slice observations, Python executions, token use, and the classical primitives used in candidate-generating programs. Within each dataset, we compute the fraction of cases covered by the two most common primitive combinations, and for cases with repeated revisions, we track changes in the primitive set from one candidate mask to the next.

We conduct three controlled ablations on matched cases while keeping GPT frozen. (i)~\emph{Quantitative measurement:} we require GPT to compute and use a quantitative feature, such as regional signal intensity for tissue segmentation or brain volume for disease classification; with measurements disabled, GPT assigns labels by visual inspection alone while retaining basic spatial operations to generate masks. (ii)~\emph{Algorithmic freedom:} \emph{Free} codes from scratch given only the target, \emph{Fixed} tunes only thresholds, seeds, and regions of interest for a prescribed algorithm, and \emph{Adaptive} selects, combines, and tunes prebuilt classical primitives, letting us test whether reusable components match open-ended coding at lower cost. (iii)~\emph{In-context examples:} we compare zero-shot and three-shot prompting on hippocampal subregions using three labeled reference cases.

\noindent\textbf{Failure decomposition and iterative refinement.}\enspace
To separate localization errors from tissue-label errors, we measure how much regional Dice improves when we correct the labels of tissue GPT has already located. At each voxel marked as foreground in both masks, we replace the predicted tissue label with the reference label. Missed tissue and false positives remain unchanged. We then recalculate Dice for each region~\cite{taha} and report the change in mean regional Dice. For classification, we examine errors by class and review the prediction scores and visual findings GPT cites to support each decision.

To assess refinement, we compare the first valid mask with the final mask submitted in the same run. We relate the change in Dice to the number of tokens used after the first mask was generated. Because GPT chooses when to stop, the association between added tokens and changes in Dice does not establish the effect of a larger token budget.

\subsection{Adaptive Harness}

We propose an \emph{Adaptive Harness} for allocating inference-time computation after GPT produces its first valid mask or class prediction (Fig.~\ref{fig:overview}). The solver itself serves as the \emph{Adaptive Judge}: the same frozen GPT reviews its current prediction alongside the imaging evidence, execution history, and remaining token budget. For example, a suspected omission from a tumor mask can prompt inspection of an adjacent slice, while a classification already supported by the available views can be submitted immediately.

The Judge can gather evidence with \textsc{Observe}, which inspects another image view, or \textsc{Measure}, which quantifies an image feature. The current candidate remains available after either action. If the evidence supports a change, \textsc{Revise} edits the segmentation program or reassesses the predicted class. The new candidate replaces the current one only after protocol authorization and the applicable format, label, and spatial validity checks. With \textsc{Stop}, the Judge submits the active candidate. The loop also ends when the budget is exhausted, and an execution failure falls back to the last authorized candidate.

\section{Experiments and Results}

\subsection{Experimental Setup}

The six segmentation tasks used six public brain MRI datasets: pediatric brain tumors (BraTS-PED, 99 cases)~\cite{pedMRI}, adult gliomas (BraTS2021, 1,251 cases)~\cite{adultMRI}, ischemic stroke lesions (ISLES2022, 250 cases)~\cite{islesMRI}, white matter hyperintensities (WMH, 170 cases)~\cite{wmhMRI}, hippocampal subregions (MSD Task04, 263 cases)~\cite{msdMRI}, and infant brain tissues (BoBs, 71 scans)~\cite{bobsMRI}. The two remaining datasets supplied three case-level classification tasks: Alzheimer's disease (AD) versus normal cognition on OASIS-1 (235 cases)~\cite{oasisMRI}, and glioma subtyping and World Health Organization (WHO) grading on UCSF-PDGM (495 cases)~\cite{ucsfMRI}. We nominally allocated 70\% of cases to training, 10\% to validation, and 20\% to testing. For WMH, we used the designated 110-case test set.

Frozen GPT-6.2 Astra analyzed each case independently in a sandbox with reasoning effort set to high, without test labels or external pretrained predictors. GPT received labeled reference cases only in the hippocampal three-shot experiment. Comparators trained or fine-tuned on target labels included four 3D foundation models (BrainIAC~\cite{tak}, MARS~\cite{marsMRI}, NeuroVFM~\cite{vfmMRI}, and Neuro-JEPA~\cite{jepaMRI}), plus nnU-Net~\cite{isensee} for segmentation and MedicalNet for classification. We evaluated performance primarily using Dice averaged over target regions~\cite{taha} for segmentation and area under the receiver operating characteristic curve (AUC) for classification. We also assessed classification accuracy.

\begin{table}[!t]
\setlength{\belowcaptionskip}{3pt}
\caption{Primary benchmarks, external validation, and GPT variant comparison. Only GPT operates zero-shot (shaded); all comparators are trained or fine-tuned on target labels. Best mean scores per row are in \textcolor{bestclr}{\textbf{bold navy}}, with second best \underline{underlined}.}
\label{tab:benchmark}
\centering
\scriptsize
\setlength{\tabcolsep}{1.5pt}
\setlength{\aboverulesep}{0pt}
\setlength{\belowrulesep}{0pt}
\setlength{\extrarowheight}{0.8pt}
\renewcommand{\arraystretch}{0.94}

\newcommand{\MRIpair}[2]{%
    \begin{tabular}[c]{@{}c@{}}
        #1\\[-1.8pt]
        {\tiny\textcolor{sdgray}{$\pm$#2}}
    \end{tabular}%
}
\newcommand{\MRIbest}[2]{\MRIpair{\textcolor{bestclr}{\textbf{#1}}}{#2}}
\newcommand{\MRIsec}[2]{\MRIpair{\underline{#1}}{#2}}

\begin{tabularx}{\linewidth}{@{}l O CCCC C@{}}
\toprule
& \multicolumn{1}{>{\columncolor{oursbg}}c}{\textbf{Zero-shot}}
& \multicolumn{4}{c}{\textbf{3D MRI Foundation Models}}
& \multicolumn{1}{c}{\textbf{Supervised}} \\
\cmidrule(lr){2-2}\cmidrule(lr){3-6}\cmidrule(l){7-7}
\textbf{Task} & \textbf{GPT-6.2\textsuperscript{*}} & BrainIAC & MARS & NeuroVFM & Neuro-JEPA & Baseline \\
\midrule

\rowcolor{secbg}
\multicolumn{6}{@{}l}{\textit{(a) Segmentation (Dice, mean $\pm$ SD)}} & \textit{nnU-Net} \\
\midrule

BraTS-PED &
\MRIbest{0.7878}{0.1397} &
\MRIpair{0.5907}{0.1655} &
\MRIpair{0.7147}{0.2027} &
\MRIpair{0.5721}{0.1528} &
\MRIpair{0.6063}{0.2064} &
\MRIsec{0.7446}{0.1675} \\[1.2pt]

BraTS2021 &
\MRIpair{0.8683}{0.1042} &
\MRIpair{0.8217}{0.1397} &
\MRIsec{0.8805}{0.1137} &
\MRIpair{0.8248}{0.1446} &
\MRIpair{0.8189}{0.1475} &
\MRIbest{0.8809}{0.0955} \\[1.2pt]

ISLES2022 &
\MRIpair{0.6264}{0.2133} &
\MRIpair{0.5679}{0.2803} &
\MRIsec{0.6514}{0.2627} &
\MRIpair{0.5935}{0.2782} &
\MRIpair{0.5825}{0.2764} &
\MRIbest{0.6564}{0.1649} \\[1.2pt]

WMH &
\MRIpair{0.5569}{0.1868} &
\MRIpair{0.4788}{0.1826} &
\MRIsec{0.5657}{0.1650} &
\MRIpair{0.4573}{0.1974} &
\MRIpair{0.4517}{0.2033} &
\MRIbest{0.5973}{0.2139} \\[1.2pt]

MSD Task04 &
\MRIpair{0.7983}{0.0421} &
\MRIpair{0.8542}{0.0294} &
\MRIbest{0.8655}{0.0351} &
\MRIpair{0.8555}{0.0331} &
\MRIpair{0.8563}{0.0335} &
\MRIsec{0.8599}{0.0331} \\[1.2pt]

BoBs &
\MRIbest{0.8002}{0.0169} &
\MRIpair{0.5767}{0.0161} &
\MRIpair{0.6246}{0.0078} &
\MRIpair{0.5879}{0.0125} &
\MRIpair{0.5713}{0.0187} &
\MRIsec{0.7301}{0.0107} \\[0.8pt]
\midrule

\rowcolor{secbg}
\multicolumn{6}{@{}l}{\textit{(b) Classification (AUC, mean $\pm$ SD)}} & \textit{MedicalNet} \\
\midrule

OASIS-1 &
\MRIbest{0.8384}{0.0624} &
\MRIpair{0.7821}{0.0657} &
\MRIsec{0.8188}{0.0590} &
\MRIpair{0.7875}{0.0649} &
\MRIpair{0.7518}{0.0700} &
\MRIpair{0.7607}{0.0692} \\[1.2pt]

UCSF subtype &
\MRIbest{0.9348}{0.0169} &
\MRIpair{0.7355}{0.0491} &
\MRIpair{0.8136}{0.0306} &
\MRIpair{0.8883}{0.0268} &
\MRIpair{0.8984}{0.0307} &
\MRIsec{0.9058}{0.0221} \\[1.2pt]

UCSF grade &
\MRIbest{0.9581}{0.0123} &
\MRIpair{0.8736}{0.0362} &
\MRIpair{0.8679}{0.0475} &
\MRIpair{0.9292}{0.0192} &
\MRIpair{0.8700}{0.0290} &
\MRIsec{0.9374}{0.0187} \\[0.8pt]
\midrule

\rowcolor{secbg}
\multicolumn{6}{@{}l}{\textit{(c) External validation on MR-RATE (WT Dice, $n=20$, missing T1ce)}} & \textit{nnU-Net} \\
\midrule

MR-RATE &
\MRIbest{0.9036}{0.1509} &
\MRIpair{0.7612}{0.0988} &
\MRIpair{0.7517}{0.1286} &
\MRIsec{0.7651}{0.1001} &
\MRIpair{0.7291}{0.1082} &
\MRIpair{0.7571}{0.1076} \\[0.8pt]
\midrule

\rowcolor{secbg}
\multicolumn{7}{@{}l}{\textit{(d) Zero-shot comparison across GPT variants (mean $\pm$ SD)}} \\
\midrule
\textbf{Task} & \multicolumn{1}{c}{GPT-6 Sol} & \multicolumn{1}{c}{GPT-6.1 Sol} & \multicolumn{1}{c}{GPT-6.2 Sol} & \multicolumn{1}{c}{GPT-6 Astra} & \multicolumn{1}{>{\columncolor{oursbg}}c}{\textbf{GPT-6.2 Astra\textsuperscript{*}}} & \multicolumn{1}{c}{GPT-6.3 Astra} \\
\midrule
BraTS-PED &
\multicolumn{1}{c}{\MRIpair{0.7010}{0.1312}} &
\MRIpair{0.7281}{0.2120} &
\MRIpair{0.7645}{0.1376} &
\MRIpair{0.7753}{0.1182} &
\multicolumn{1}{>{\columncolor{oursbg}}c}{\MRIbest{0.7878}{0.1397}} &
\MRIsec{0.7846}{0.1355} \\[1.2pt]

OASIS-1 &
\multicolumn{1}{c}{\MRIpair{0.8009}{0.0660}} &
\MRIpair{0.8009}{0.0648} &
\MRIpair{0.8330}{0.0624} &
\MRIpair{0.8089}{0.0610} &
\multicolumn{1}{>{\columncolor{oursbg}}c}{\MRIsec{0.8384}{0.0624}} &
\MRIbest{0.8839}{0.0512} \\[0.8pt]
\bottomrule
\end{tabularx}

\par\vspace{2.5pt}

\begin{minipage}{\linewidth}
{\fontsize{6pt}{3pt}\selectfont
\textsuperscript{*}Default zero-shot solver (GPT-6.2 Astra) used in (a)--(c). \emph{Training:} nnU-Net ran 1,000 epochs; all other baselines ran 200 epochs.}
\end{minipage}
\end{table}

\subsection{Zero-Shot Performance}

\noindent\textbf{Primary benchmarks.}\enspace
GPT ranked first by mean Dice or AUC on five of the nine primary tasks (Table~\ref{tab:benchmark}a--b). GPT achieved the highest mean Dice on pediatric tumors (Dice 0.7878 versus 0.7446 for nnU-Net) and infant tissue segmentation (0.8002 versus 0.7301 for nnU-Net). On three other segmentation tasks, GPT trailed nnU-Net by 0.0126 on adult gliomas, 0.0300 on stroke lesions, and 0.0404 on WMH. The largest segmentation deficit occurred on hippocampal subregions (0.7983 versus 0.8655 for MARS). On each of the three classification tasks, GPT ranked first by mean AUC: 0.8384 for AD versus normal cognition, 0.9348 for glioma subtype, and 0.9581 for glioma grade.

\noindent\textbf{External validation with newly annotated cases.}\enspace
Public segmentation benchmarks distribute both scans and reference masks. Whether GPT encountered these masks during pretraining is unknown. We therefore evaluated 20 postoperative glioma cases from MR-RATE, which provides scans without whole-tumor masks~\cite{mrrate}. Specialist physicians created new masks following the BraTS 2024 definition~\cite{brats2024post}. They included the tumor core and surrounding nonenhancing FLAIR hyperintensity and excluded the resection cavity. We withheld the new masks from all six models and used them only to score the submitted predictions. Although GPT may have encountered the public scans, it could not have memorized these study-specific reference masks during pretraining.

The three sequences available in MR-RATE are T1-weighted, T2-weighted, and FLAIR. The dataset does not provide contrast-enhanced T1-weighted (T1ce) images. We supplied all six models with the three available sequences and zero-filled the T1ce channel for the five segmentation baselines trained on BraTS 2024. GPT remained frozen. We used no MR-RATE scans or labels for task-specific training, fine-tuning, or in-context examples. Mean whole-tumor Dice was 0.9036 for GPT, compared with 0.7651 for the best-performing baseline (NeuroVFM) and 0.7571 for nnU-Net (Table~\ref{tab:benchmark}c).

\noindent\textbf{Model variants.}\enspace
We compared six GPT variants on BraTS-PED segmentation and OASIS-1 classification (Table~\ref{tab:benchmark}d). On BraTS-PED, mean Dice was highest for GPT-6.2 Astra (0.7878), followed by GPT-6.3 Astra (0.7846). GPT-6.3 Astra led on OASIS-1 with an AUC of 0.8839. Gemini 4 Neon achieved a mean Dice of 0.7089 on BraTS-PED. In both GPT-6 and GPT-6.2, Astra had a higher score than Sol on each of the two tasks.

\subsection{How GPT Solved the Tasks}

We traced how GPT turned an observation on a two-dimensional slice into a prediction for the full scan. Our analysis covered 496 segmentation records with 2,962 successful Python executions and traces from all three classification tasks. For each record, we matched the images GPT inspected to its reported findings, tool calls, executed code, and candidate predictions. The sandbox let GPT inspect selected slices, run code on the original 3D volume, and overlay a candidate mask on the source images. At that point it could submit the mask, adjust a parameter, or change the operations used to build it.

\begin{figure}[!htb]
\centering
\includegraphics[width=\linewidth]{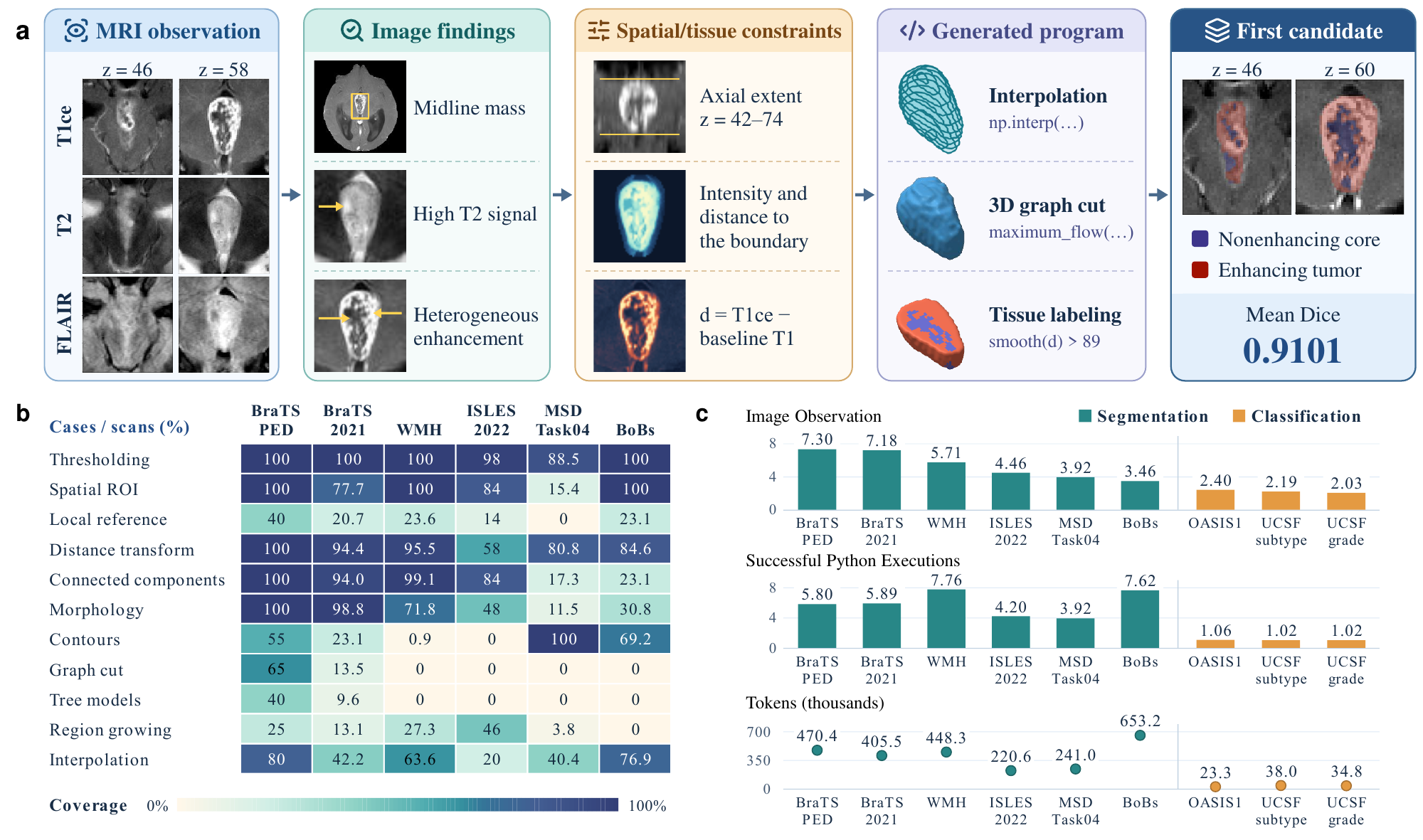}
\caption{From selected MRI slices to a prediction for the whole scan. (a) In a pediatric tumor, axial contours constrain the lesion extent, a 3D graph cut refines the boundary, and contrast enhancement distinguishes tissue within the mask. The first candidate achieves a mean Dice of 0.9101. (b) For each of six segmentation tasks, the heat map shows the percentage of cases or scans in which a candidate-generating program used the indicated component. Each case can use more than one component. (c) For each task, the plots show how many times GPT inspected images or successfully executed Python and how many tokens it used, averaged over all records.}
\label{fig:programs}
\end{figure}

\noindent\textbf{Segmentation.}\enspace
Fig.~\ref{fig:programs}a follows GPT from image inspection to its first mask for a pediatric tumor near the third ventricle. The mass had high T2 signal and heterogeneous enhancement. GPT used the visible margins to define an axial range (slices 42--74) and interpolated contours across that range to estimate the extent of the mass. Its Python program refined this estimate with a 3D graph cut that used both local image intensities and distance to the estimated boundary. To separate enhancing tissue from the nonenhancing core, the program subtracted an estimated baseline T1 signal from the contrast-enhanced T1 signal and thresholded the smoothed difference. These steps produced a first mask with a mean Dice of 0.9101 before GPT made any further revisions.

We first asked whether GPT used the same algorithm for different patients with the same segmentation task. We summarized each case by the set of core operations used to generate its candidate masks. For each dataset separately, we ranked these sets by frequency and measured how many cases shared one of the two most common sets. Thresholding, distance transforms, connected components, and morphology recurred across tasks. Every hippocampal case used contours, while graph cuts and tree-based models appeared mainly in tumor cases (Fig.~\ref{fig:programs}b). The two most common combinations accounted for 91.8\% of WMH cases and 96.2\% of hippocampal cases, but only 25.0\% of pediatric tumor cases and 49.8\% of adult glioma cases. Thus, even when the target was the same, GPT varied how it combined operations from one tumor case to the next.

We analyzed 251 BraTS2021 cases to examine changes in algorithmic composition across successive revisions of the segmentation mask. GPT retained largely the same core algorithmic components in 150 cases (59.8\%) and modified some components in 69 cases (27.5\%). The remaining 32 cases (12.7\%) had only one mask version.

\noindent\textbf{Classification.}\enspace
 In a UCSF-PDGM grading case, the trace linked specific image findings directly to the predicted class. GPT requested axial and sagittal views through the lesion and identified a small enhancing solid nodule. It noted that the lesion lacked a thick, irregular enhancing rim and showed no marked necrosis. GPT cited this combination when assigning WHO grade III, which matched the reference label. It reached that decision from the selected views without first writing a program to delineate the tumor.

Across the three classification tasks, GPT averaged 2.03--2.40 image observations and 1.02--1.06 successful Python executions per record. Across the six segmentation tasks, the corresponding ranges were 3.46--7.30 observations and 3.92--7.76 executions (Fig.~\ref{fig:programs}c). Some classification scripts simply saved the predicted class and score. Explicit measurements of disease-specific biomarkers were uncommon. The traces therefore point to different roles for code: it constructed spatial labels in segmentation, while in classification it could simply record a judgment GPT had already made from the images.

\begin{figure}[!htb]
\centering
\includegraphics[width=\linewidth]{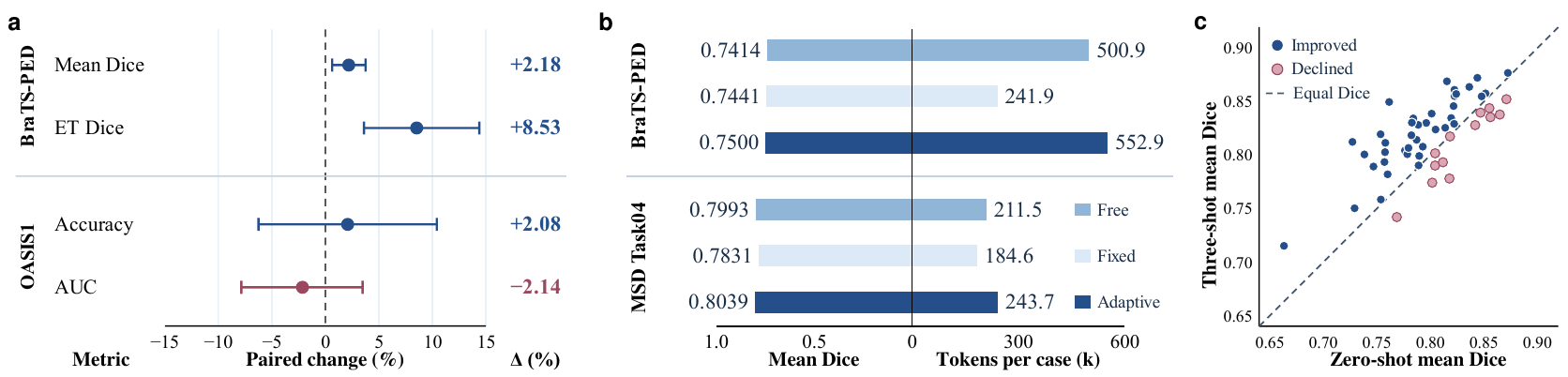}
\caption{Effects of measurement requirements, algorithm choice, and labeled examples with frozen GPT. (a) Paired changes in performance when GPT was required to use quantitative image measurements versus when it relied on visual assessment alone. BraTS-PED outcomes are mean Dice and Dice for enhancing tumor (ET). OASIS-1 outcomes are accuracy and AUC. Differences are expressed in percentage points. (b) Algorithm choice ($n=5$ matched cases per dataset). Within BraTS-PED and MSD Task04, each method was evaluated on the same five cases. Rows show mean Dice and mean token use (thousands per case) for unrestricted coding (\emph{Free}), a fixed algorithm with case-specific parameters (\emph{Fixed}), and flexible primitive composition (\emph{Adaptive}), from top to bottom. (c) Each point compares zero-shot and three-shot mean subregion Dice for one of 52 hippocampal cases. Points above the diagonal indicate a gain with three labeled examples.}
\label{fig:interventions}
\end{figure}

\noindent\textbf{Quantitative measurements.}\enspace
GPT achieved similar scores when measurement use was optional (Table~\ref{tab:benchmark}) and when it was required. Relative to visual assessment alone, requiring measurements increased BraTS-PED mean Dice by 2.18 percentage points and enhancing-tumor Dice by 8.53 points (Fig.~\ref{fig:interventions}a). On OASIS-1, accuracy rose by 2.08 points while AUC fell by 2.14 points. GPT may have given greater weight to a measurement such as brain volume when the visual findings were equivocal. Low volume could raise the AD score enough to correct a borderline AD diagnosis. If a control also had low volume, the same cue could move that control above an AD case in the score ranking. That pair would then count against AUC even if neither label changed.

\noindent\textbf{Algorithmic choice.}\enspace
The primary GPT results in Table~\ref{tab:benchmark} used unrestricted coding (\emph{Free}). To test the effect of algorithm choice, we kept GPT frozen and compared all three conditions on the same five cases per task (Fig.~\ref{fig:interventions}b). On BraTS-PED, tuning a fixed algorithm (\emph{Fixed}) used 51.7\% fewer tokens than \emph{Free}, with mean Dice of 0.7441 and 0.7414, respectively. On MSD Task04, mean Dice fell from 0.7993 with \emph{Free} to 0.7831 with \emph{Fixed}. Flexible primitive composition (\emph{Adaptive}) raised mean Dice to 0.8039 and used 32.0\% more tokens than \emph{Fixed}. In the five hippocampal cases, allowing GPT to choose the primitives recovered the drop in mean Dice observed with the fixed algorithm.

\noindent\textbf{Three-shot in-context learning.}\enspace
We gave frozen GPT three labeled reference cases showing how to divide the hippocampus into anterior and posterior subregions. Compared with zero-shot prompting on the same 52 cases, three-shot prompting increased mean subregion Dice by 1.99 percentage points and improved 39 individual predictions (Fig.~\ref{fig:interventions}c). Anterior and posterior Dice rose by 1.95 and 2.02 points, respectively, and whole-hippocampus Dice reached 0.8438. In the five cases with the lowest zero-shot subregion Dice, the mean subregion gain was 5.27 points, compared with 2.23 points for the whole hippocampus. For these difficult cases, three labeled examples provided a way to improve agreement with the reference subregions without training a new model.

\subsection{Failure Patterns and Iterative Refinement}

\begin{figure}[!htb]
\centering
\includegraphics[width=\linewidth]{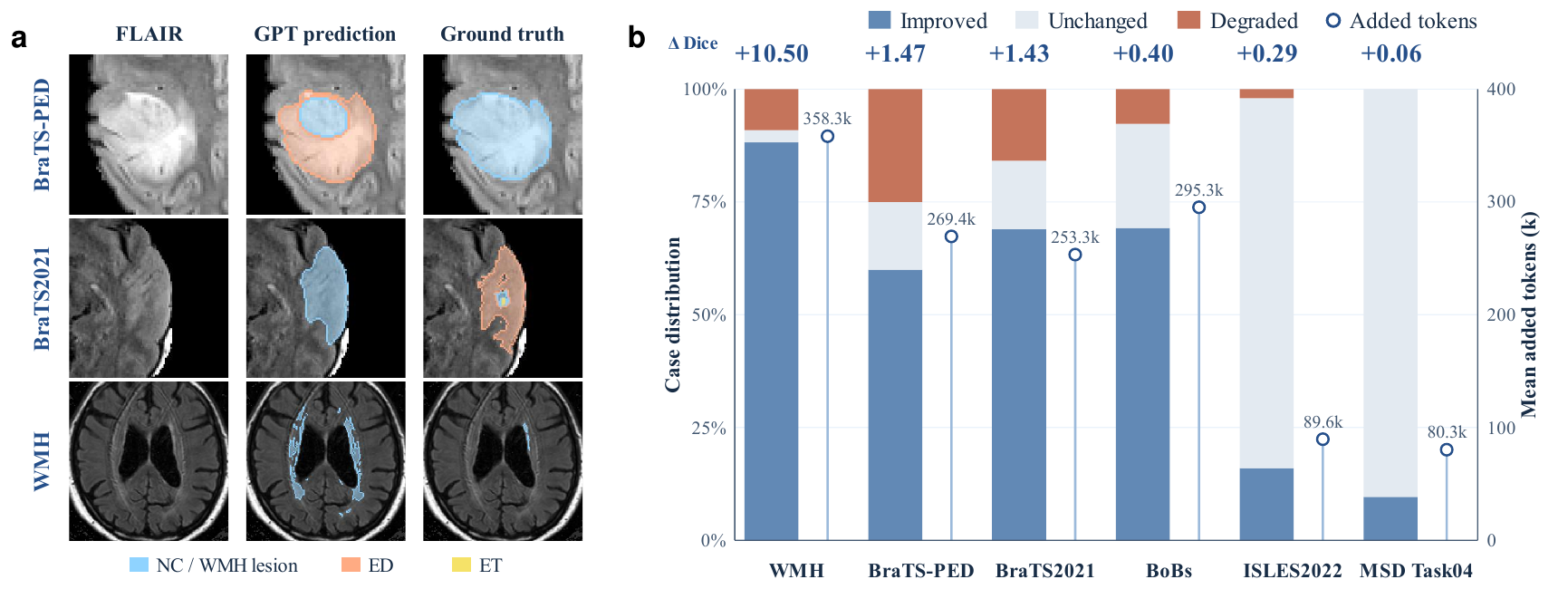}
\caption{Segmentation failure patterns and changes in Dice during refinement. (a) FLAIR images, predicted masks, and reference masks for BraTS-PED, BraTS2021, and WMH. Blue indicates nonenhancing core in tumor cases and lesions in WMH. Orange indicates edema and yellow indicates enhancing tumor. (b) Bars show the proportions of cases with higher, unchanged, or lower Dice at final submission than at the first candidate. Numbers above bars show the mean change in Dice in percentage points. Circles show mean additional tokens per scan, in thousands.}
\label{fig:failure}
\end{figure}

\noindent\textbf{Subregion errors hidden by whole-tumor Dice.}\enspace
In a pediatric tumor case from BraTS-PED, the whole-tumor mask achieved a Dice of 0.848. Within that mask, GPT labeled 16,497 nonenhancing tumor voxels as edema and missed the entire enhancing component. Neither the missing component nor the misassigned voxels were corrected in the final mask (Fig.~\ref{fig:failure}a). Confusing edema with nonenhancing tumor leaves whole-tumor Dice unchanged because both lie within the tumor mask. Across cases, replacing predicted labels with reference labels only where the foregrounds overlapped raised mean regional Dice by 11.70 percentage points on BraTS-PED and 15.12 points on BoBs. These gains quantify the loss from labeling errors within tissue GPT had already located.

\noindent\textbf{Missed tumor tissue and off-target WMH predictions.}\enspace
In the pediatric tumor cohort, 70.0\% of masks missed part of the tumor and 45.0\% contained subregion labeling errors. These errors could coexist. Extending a mask could recover missing tumor, but a voxel already labeled as edema would keep that label unless GPT also revised its subregion assignment. On WMH, 86.4\% of scans contained off-target predictions. Here, removing a false positive could improve overlap, provided the revision preserved the true lesions.

\noindent\textbf{From imaging findings to a grade III prediction.}\enspace
On OASIS-1, nine of GPT's 12 errors were AD predictions in cognitively normal participants. The UCSF-PDGM traces illustrate the distinction between describing a lesion and assigning its grade. In its one correct grade III prediction, GPT cited both the enhancing solid nodule it saw and the thick irregular rim and marked necrosis it did not see. Here, both the presence and the absence of imaging findings informed the decision. In seven of the eight grade III tumors, however, GPT selected another grade. The macro-averaged AUC of 0.9581 captures ranking across grades. Determining whether GPT missed a feature or interpreted it differently in the seven misgraded cases would require inspecting their individual traces.

\noindent\textbf{WMH benefited most from revision.}\enspace
Table~\ref{tab:benchmark} reports Dice for the final segmentation mask GPT submitted for each case. To quantify what changed after the first attempt, we paired the first valid segmentation candidate with the final submission from the same run across 496 zero-shot cases (Fig.~\ref{fig:failure}b). On WMH, GPT typically revised its initial segmentation at least twice before submitting the final mask. Across all 110 WMH scans, mean Dice increased by 10.50 percentage points from first to final submission, with gains in 97 scans. This difference captures the cumulative change across all revisions in a run.

The computational cost was substantial on both WMH and BoBs. Mean token use after the first mask was 358,300 per WMH scan and 295,300 per BoBs scan. On BoBs, nine of 13 scans improved, yet mean Dice rose by only 0.40 points. The types of errors offer a possible explanation. In WMH segmentation, removing an off-target prediction can directly improve overlap. On BoBs, assigning the reference tissue labels to voxels within the overlapping foreground raised mean regional Dice by 15.12 points without changing the extent of the mask. The much smaller gain during self-revision suggests that identifying which voxels to relabel may have limited the benefit of further review.

Revision sometimes reduced Dice: five of 20 final BraTS-PED masks scored below the first candidate. GPT chose when to stop, so the paired results describe the outcome of the revisions it undertook. They cannot establish how much a further round would help any given case. We therefore tested whether a verifier could use the current mask and source images to identify a specific correction before committing to further computation.

\subsection{Adaptive Harness}

Because revisions varied in both cost and benefit, we tested whether GPT could decide when to review an initial prediction and when to submit it. For each case, all three policies received the same first valid candidate. \emph{Direct} submitted it immediately. \emph{Static} followed a predefined protocol for checking the candidate before submission. \emph{Judge}, the Adaptive Harness, used the current prediction and the evidence gathered so far to decide whether to inspect another view, take a measurement, revise the prediction, or stop.

\begin{table}[!t]
\setlength{\belowcaptionskip}{3pt}
\caption{Adaptive Harness (\textbf{Judge}, shaded) performance and efficiency. (a) Routine cohorts (top 3: Dice; bottom 3: AUC): green tags show token savings vs.\ Static. (b) Challenging cases ($n=10$/task, Dice): green tags show paired Judge$-$Direct gain (pp). Best scores are in \textcolor{bestclr}{\textbf{bold navy}}.}
\label{tab:harness}
\centering
\scriptsize
\setlength{\tabcolsep}{2.2pt}
\setlength{\aboverulesep}{0pt}
\setlength{\belowrulesep}{0pt}
\setlength{\extrarowheight}{1.0pt}
\renewcommand{\arraystretch}{1.04}

\newcommand{\Hbest}[1]{\textcolor{bestclr}{\textbf{#1}}}
\newcommand{\Htag}[1]{\makebox[2.85em][r]{\tiny\textcolor{gainclr}{\textbf{#1}}}}
\newcommand{\Htagm}[1]{\makebox[2.85em][r]{\tiny\textcolor{gainclr}{#1}}}
\newcommand{\Htagb}[1]{\makebox[2.1em][r]{\tiny\textcolor{gainclr}{\textbf{#1}}}}
\newcommand{\Htagbm}[1]{\makebox[2.1em][r]{\tiny\textcolor{gainclr}{#1}}}
\newcommand{\Hztagb}[1]{\makebox[2.1em][r]{\tiny\textcolor{sdgray}{#1}}}

\begin{minipage}[t]{0.492\linewidth}
\centering
\begin{tabularx}{\linewidth}{@{}X r r >{\columncolor{oursbg}}r@{}}
\toprule
\rowcolor{secbg}
\multicolumn{4}{@{}l}{\textit{(a) Routine cohorts} {\tiny(tokens vs.\ Static)}} \\
\midrule
\textbf{Task} & Direct & Static & \textbf{Judge} {\tiny(saved)} \\
\midrule
BraTS-PED  & 0.7074 & 0.7542 & \Hbest{0.7545}\,\Htagm{$-$3.9\%} \\
MSD Task04 & 0.7998 & \Hbest{0.7999} & 0.7998\,\Htag{$-$10.5\%} \\
WMH        & 0.5713 & \Hbest{0.5962} & 0.5921\,\Htagm{$-$7.2\%} \\
\arrayrulecolor{black!18}\midrule\arrayrulecolor{black}
OASIS-1    & 0.8482 & 0.8482 & 0.8482\,\Htag{$-$30.7\%} \\
UCSF sub.  & \Hbest{0.9107} & 0.9088 & \Hbest{0.9107}\,\Htag{$-$31.2\%} \\
UCSF grade & 0.9528 & 0.9528 & 0.9528\,\Htag{$-$30.2\%} \\
\bottomrule
\end{tabularx}
\end{minipage}%
\hfill
\begin{minipage}[t]{0.486\linewidth}
\centering
\begin{tabularx}{\linewidth}{@{}X r r >{\columncolor{oursbg}}r@{}}
\toprule
\rowcolor{secbg}
\multicolumn{4}{@{}l}{\textit{(b) Challenging cases} {\tiny($\Delta$ vs.\ Direct, pp)}} \\
\midrule
\textbf{Task} & Direct & Static & \textbf{Judge} {\tiny(gain)} \\
\midrule
BraTS-PED  & 0.6723 & \Hbest{0.7615} & 0.7607\,\Htagb{+8.84} \\
BraTS2021  & 0.4985 & \Hbest{0.5203} & 0.5199\,\Htagb{+2.14} \\
WMH        & 0.0931 & 0.1390 & \Hbest{0.1475}\,\Htagb{+5.44} \\
ISLES2022  & 0.2929 & \Hbest{0.2938} & \Hbest{0.2938}\,\Htagbm{+0.09} \\
MSD Task04 & 0.7375 & 0.7375 & 0.7375\,\Hztagb{0.00} \\
BoBs       & 0.7904 & 0.7904 & 0.7904\,\Hztagb{0.00} \\
\bottomrule
\end{tabularx}
\end{minipage}
\end{table}

\noindent\textbf{Adaptive review on routine cases.}\enspace
On routine segmentation cases, review improved the initial mask most on BraTS-PED and WMH. Compared with Direct, Judge increased mean Dice by 4.71 percentage points on BraTS-PED and 2.08 points on WMH. MSD Task04 Dice was 0.7998 under both policies. Compared with Static, Judge used 3.9--10.5\% fewer end-to-end tokens, with mean Dice differing by at most 0.0041 (Table~\ref{tab:harness}a).

The largest token savings were in classification, where Judge submitted the initial prediction at its first decision in 243 of 246 cases. Compared with Static, Judge used 30.2--31.2\% fewer tokens, with the same AUC on OASIS-1 and glioma grading and a 0.0019 higher AUC on glioma subtyping. Further review corrected one glioma grading error without introducing new errors. No classification case required a technical fallback.

\noindent\textbf{Error recovery in low-Dice cases.}\enspace
To examine error recovery, we selected ten cases with low initial Dice from each of the six segmentation datasets (60 cases in total). Compared with Direct, Judge increased mean Dice by 8.84 percentage points on BraTS-PED, 5.44 on WMH, and 2.14 on BraTS2021 (Table~\ref{tab:harness}b). In contrast, mean Dice changed by less than 0.1 percentage points on ISLES2022 and remained the same as Direct on both MSD Task04 and BoBs. Static and Judge differed by less than 0.001 Dice on both tumor datasets, but Judge used 29.4\% fewer tokens after the initial mask on BraTS-PED.

\begin{figure}[!htb]
\centering
\includegraphics[width=\linewidth]{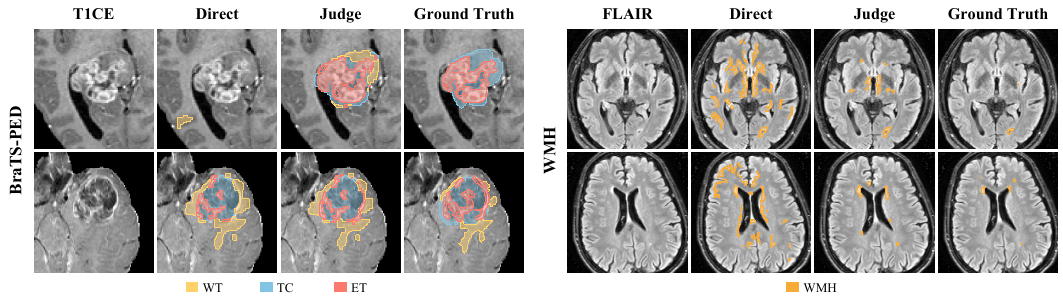}
\Description{Four pairs of images compare initial and revised masks. The pediatric examples recover tumor tissue and the white matter examples remove false positives.}
\caption{The two largest gains in Dice from Direct to Judge on BraTS-PED (left) and WMH (right). Each row shows the input image, initial mask, revised mask, and reference mask for the same patient. Judge recovered missed pediatric tumor regions and removed off-target WMH predictions in these selected examples. WT denotes whole tumor, TC tumor core, and ET enhancing tumor.}
\label{fig:corrections}
\end{figure}

Fig.~\ref{fig:corrections} shows the largest corrections within the pediatric tumor and WMH cohorts. For one pediatric case, Judge reran the segmentation after identifying missing enhancing and central tumor regions. Mean Dice rose from 0.0642 to 0.8648. That case alone contributed about 8.0 of the 8.84 percentage points gained across the ten pediatric tumor cases selected for low initial Dice. In a WMH case, removing off-target predictions improved overlap despite a rise in false negatives. Across the ten selected WMH scans, Judge outscored Static by 0.85 points, although mean Dice remained low at 0.1475.

\section{Discussion}

\noindent\textbf{Interpretability through executable programs.}\enspace
Executable programs make individual segmentation decisions open to inspection. In pediatric tumor segmentation, contours constrained the search, a graph cut refined the boundary, and a T1 signal comparison identified enhancing tissue. If an enhancing region is missing, a reviewer can check whether it lay outside the contours or fell below the threshold, then rerun the relevant step on the same scan. This reveals what the model executed, while assessing whether its rules are clinically appropriate still requires checking them against the source images.

\noindent\textbf{Complementarity with specialist models.}\enspace
The lead of nnU-Net on BraTS2021 illustrates the value of a specialist trained on representative scans with a consistent target definition. The same hypothesis could be tested in standardized CT organ segmentation. On MR-RATE, GPT used the three available sequences directly, while the specialist baselines received a zero-filled contrast-enhanced T1 channel. The 20 postoperative cases support further study of transfer, although the cohort size and different input handling limit the comparison. A hybrid system could start with a specialist mask and ask GPT to check a specific boundary when anatomy or acquisition differs from training.

\noindent\textbf{Model choice and inference cost.}\enspace
Case-specific programming incurs a recurring cost of \$0.76--2.61 per BraTS-PED case and \$0.09--0.15 per classification case at the GPT API rates used here. GPT-6 Astra achieved 0.7753 Dice on BraTS-PED at \$0.76 per case. Gemini 4 Neon reached 0.7089 at about 2.7 times the cost of GPT-6.2 Astra, which achieved a mean Dice of 0.7878 on the same task. From GPT-6 to GPT-6.3 Astra, OASIS-1 AUC rose from 0.8089 to 0.8839, while BraTS-PED Dice peaked at GPT-6.2. Early stopping offered further savings: Judge used 30.2--31.2\% fewer tokens than fixed verification on routine classification. The traces provide a way to examine whether future gains come from better image interpretation or better choices about which tools to use.

\noindent\textbf{Imaging tasks beyond brain MRI.}\enspace
Case-specific programs may be most useful when clinical criteria are stable across acquisitions or labeled examples are scarce. In ultrasound, probe angle and scanner settings vary, but anatomical landmarks still define a valid measurement plane. A program could check those landmarks before measuring a diameter. For rare brain diseases, published imaging criteria could guide a search for lesions on specific MRI sequences. NOVA's expert annotations across 281 rare brain pathologies offer a way to test whether such guidance improves lesion localization~\cite{bercea2025nova}.

\noindent\textbf{Tools for revision and on-premises deployment.}\enspace
The next harness should select a check specific to the suspected error. On BoBs, reference-based relabeling raised regional Dice by 15.12 points, while self-revision gained only 0.40. A registered infant brain atlas could flag an implausible label and direct GPT to inspect that region before editing. BrReMark shows that a 7B model can learn to mark and revisit a suspected abnormality~\cite{li2026brremark}. To build an on-premises solver, we could distill verified GPT tool calls into an open-weight multimodal model and use gains and losses after revision to train it when to edit or stop. Both the model and its tools could then run on hospital hardware.

\section{Conclusion}
Our findings shed new light on how language models can contribute to medical image computing. A frozen model can turn a clinical question into a program for an individual scan, with each operation open to review. Such programs could complement specialists when the task or acquisition changes. The gains from GPT-6 to GPT-6.3, released three months apart, motivate testing whether newer models can select views or measurements that reveal and help correct their errors. How many medical imaging tasks could we revisit by giving a model just the images, the clinical question, and a few basic tools?


\bibliographystyle{splncs04}
\bibliography{references}

@article{isensee,
  author        = {Isensee, F. and others},
  title         = {{nnU-Net: a self-configuring method for deep learning-based biomedical image segmentation}},
  journal       = {Nature Methods},
  volume        = {18},
  pages         = {203--211},
  year          = {2021},
  doi           = {10.1038/s41592-020-01008-z}
}

@article{ma,
  author        = {Ma, J. and others},
  title         = {{Segment anything in medical images}},
  journal       = {Nature Communications},
  volume        = {15},
  pages         = {654},
  year          = {2024},
  doi           = {10.1038/s41467-024-44824-z}
}

@article{tak,
  author        = {Tak, D. and others},
  title         = {{A generalizable foundation model for analysis of human brain MRI}},
  journal       = {Nature Neuroscience},
  volume        = {29},
  pages         = {945--956},
  year          = {2026},
  doi           = {10.1038/s41593-026-02202-6}
}

@article{moor,
  author        = {Moor, M. and others},
  title         = {{Foundation models for generalist medical artificial intelligence}},
  journal       = {Nature},
  volume        = {616},
  pages         = {259--265},
  year          = {2023},
  doi           = {10.1038/s41586-023-05881-4}
}

@inproceedings{brown,
  author        = {Brown, T. B. and others},
  title         = {{Language Models are Few-Shot Learners}},
  booktitle     = {NeurIPS},
  year          = {2020},
  url           = {https://proceedings.neurips.cc/paper/2020/file/1457c0d6bfcb4967418bfb8ac142f64a-Paper.pdf}
}

@article{tu,
  author        = {Tu, T. and others},
  title         = {{Towards Generalist Biomedical AI}},
  journal       = {NEJM AI},
  volume        = {1},
  pages         = {AIoa2300138},
  year          = {2024},
  doi           = {10.1056/AIoa2300138}
}

@misc{bai,
  author        = {Bai, F. and Du, Y. and Huang, T. and Meng, M. Q.-H. and Zhao, B.},
  title         = {{M3D: Advancing 3D Medical Image Analysis with Multi-Modal Large Language Models}},
  archivePrefix = {arXiv},
  eprint        = {2404.00578},
  howpublished  = {arXiv:2404.00578},
  year          = {2024},
  url           = {https://arxiv.org/abs/2404.00578}
}

@article{strotzer,
  author        = {Strotzer, Q. D. and others},
  title         = {{Toward Foundation Models in Radiology? Quantitative Assessment of GPT-4V's Multimodal and Multianatomic Region Capabilities}},
  journal       = {Radiology},
  volume        = {313},
  pages         = {e240955},
  year          = {2024},
  doi           = {10.1148/radiol.240955}
}

@inproceedings{yao,
  author        = {Yao, S. and others},
  title         = {{ReAct: Synergizing Reasoning and Acting in Language Models}},
  booktitle     = {ICLR},
  year          = {2023},
  url           = {https://openreview.net/forum?id=WE_vluYUL-X}
}

@inproceedings{gupta,
  author        = {Gupta, T. and Kembhavi, A.},
  title         = {{Visual Programming: Compositional Visual Reasoning Without Training}},
  booktitle     = {CVPR},
  year          = {2023},
  url           = {https://openaccess.thecvf.com/content/CVPR2023/papers/Gupta_Visual_Programming_Compositional_Visual_Reasoning_Without_Training_CVPR_2023_paper.pdf}
}

@inproceedings{suris,
  author        = {Suris, D. and Menon, S. and Vondrick, C.},
  title         = {{ViperGPT: Visual Inference via Python Execution for Reasoning}},
  booktitle     = {ICCV},
  year          = {2023},
  url           = {https://openaccess.thecvf.com/content/ICCV2023/papers/Suris_ViperGPT_Visual_Inference_via_Python_Execution_for_Reasoning_ICCV_2023_paper.pdf}
}

@inproceedings{fallahpour,
  author        = {Fallahpour, A. and Ma, J. and Munim, A. and Lyu, H. and Wang, B.},
  title         = {{MedRAX: Medical Reasoning Agent for Chest X-ray}},
  booktitle     = {Proceedings of the 42nd International Conference on Machine Learning},
  series        = {PMLR},
  volume        = {267},
  pages         = {15661--15676},
  year          = {2025},
  url           = {https://proceedings.mlr.press/v267/fallahpour25a.html}
}

@article{huangseg,
  author        = {Huang, Z. and others},
  title         = {{MedSegAgent: A Universal and Scalable Multi-Agent System for Instructive Medical Image Segmentation}},
  journal       = {IEEE Journal of Biomedical and Health Informatics},
  volume        = {30},
  pages         = {8751--8762},
  year          = {2026},
  doi           = {10.1109/JBHI.2026.3677444}
}

@misc{erdur,
  author        = {Erdur, A. C. and Scholz, D. and Pan, J. and Wiestler, B. and Rueckert, D. and Peeken, J. C.},
  title         = {{Agentic Large Language Models for Training-Free Neuro-Radiological Image Analysis}},
  archivePrefix = {arXiv},
  eprint        = {2604.16729},
  howpublished  = {arXiv:2604.16729},
  year          = {2026},
  url           = {https://arxiv.org/abs/2604.16729}
}

@misc{hamdi,
  author        = {Hamdi, A. and Hinojosa, C.},
  title         = {{RadContour: Can Frozen Multimodal LLMs Segment 3D Medical Images?}},
  archivePrefix = {arXiv},
  eprint        = {2611.36109},
  howpublished  = {arXiv:2611.36109},
  year          = {2026},
  url           = {https://arxiv.org/abs/2611.36109}
}

@misc{cao,
  author        = {Cao, S. and others},
  title         = {{Medical Image Segmentation Is Now Just Another Coding Task}},
  archivePrefix = {arXiv},
  eprint        = {2611.31673},
  howpublished  = {arXiv:2611.31673},
  year          = {2026},
  url           = {https://arxiv.org/abs/2611.31673}
}

@article{taha,
  author        = {Taha, A. A. and Hanbury, A.},
  title         = {{Metrics for evaluating 3D medical image segmentation: analysis, selection, and tool}},
  journal       = {BMC Medical Imaging},
  volume        = {15},
  pages         = {29},
  year          = {2015},
  doi           = {10.1186/s12880-015-0068-x}
}

@misc{pedMRI,
  author        = {Fathi Kazerooni, A. and others},
  title         = {{BraTS-PEDs: Results of the Multi-Consortium International Pediatric Brain Tumor Segmentation Challenge 2023}},
  archivePrefix = {arXiv},
  eprint        = {2407.08855},
  howpublished  = {arXiv:2407.08855},
  year          = {2024},
  url           = {https://arxiv.org/abs/2407.08855}
}

@misc{adultMRI,
  author        = {Baid, U. and others},
  title         = {{The RSNA-ASNR-MICCAI BraTS 2021 Benchmark on Brain Tumor Segmentation and Radiogenomic Classification}},
  archivePrefix = {arXiv},
  eprint        = {2107.02314},
  howpublished  = {arXiv:2107.02314},
  year          = {2021},
  url           = {https://arxiv.org/abs/2107.02314}
}

@article{islesMRI,
  author        = {Hernandez Petzsche, M. R. and others},
  title         = {{ISLES 2022: A multi-center magnetic resonance imaging stroke lesion segmentation dataset}},
  journal       = {Scientific Data},
  volume        = {9},
  pages         = {762},
  year          = {2022},
  doi           = {10.1038/s41597-022-01875-5}
}

@article{wmhMRI,
  author        = {Kuijf, H. J. and others},
  title         = {{Standardized Assessment of Automatic Segmentation of White Matter Hyperintensities and Results of the WMH Segmentation Challenge}},
  journal       = {IEEE Transactions on Medical Imaging},
  volume        = {38},
  pages         = {2556--2568},
  year          = {2019},
  doi           = {10.1109/TMI.2019.2905770}
}

@article{msdMRI,
  author        = {Antonelli, M. and others},
  title         = {{The Medical Segmentation Decathlon}},
  journal       = {Nature Communications},
  volume        = {13},
  pages         = {4128},
  year          = {2022},
  doi           = {10.1038/s41467-022-30695-9}
}

@article{bobsMRI,
  author        = {Feczko, E. and others},
  title         = {{Baby Open Brains: An open-source dataset of infant brain segmentations}},
  journal       = {Scientific Data},
  volume        = {12},
  pages         = {1423},
  year          = {2025},
  doi           = {10.1038/s41597-025-05404-y}
}

@article{oasisMRI,
  author        = {Marcus, D. S. and others},
  title         = {{Open Access Series of Imaging Studies (OASIS): Cross-sectional MRI data in young, middle aged, nondemented, and demented older adults}},
  journal       = {Journal of Cognitive Neuroscience},
  volume        = {19},
  pages         = {1498--1507},
  year          = {2007},
  doi           = {10.1162/jocn.2007.19.9.1498}
}

@misc{ucsfMRI,
  author        = {Calabrese, E. and others},
  title         = {{The University of California San Francisco Preoperative Diffuse Glioma MRI (UCSF-PDGM) (Version 1)}},
  howpublished  = {The Cancer Imaging Archive},
  year          = {2022},
  doi           = {10.7937/tcia.bdgf-8v37}
}

@article{marsMRI,
  author        = {Qiu, Z. and others},
  title         = {{Large-scale multi-sequence pretraining for generalizable MRI analysis in versatile clinical applications}},
  journal       = {Nature Biomedical Engineering},
  year          = {2026},
  doi           = {10.1038/s41551-026-01740-5}
}

@article{vfmMRI,
  author        = {Kondepudi, A. and others},
  title         = {{Health system learning enables generalist neuroimaging models}},
  journal       = {Nature Medicine},
  volume        = {32},
  pages         = {2831--2837},
  year          = {2026},
  doi           = {10.1038/s41591-026-04497-1}
}

@misc{jepaMRI,
  author        = {Huang, H. and others},
  title         = {{Learning Sparse Latent Predictive Foundation Model for Multimodal Neuroimaging}},
  archivePrefix = {arXiv},
  eprint        = {2606.14957},
  howpublished  = {arXiv:2606.14957},
  year          = {2026},
  url           = {https://arxiv.org/abs/2606.14957}
}

@misc{mrrate,
  author        = {{Forithmus}},
  title         = {{MR-RATE}: A Vision-Language Foundation Model and Dataset for Magnetic Resonance Imaging},
  howpublished  = {Hugging Face Datasets},
  year          = {2026},
  url           = {https://huggingface.co/datasets/Forithmus/MR-RATE}
}

@misc{brats2024post,
  author        = {Correia de Verdier, Maria and Saluja, Rachit and Gagnon, Louis and LaBella, Dominic and Baid, Ujjwall and others},
  title         = {The 2024 Brain Tumor Segmentation ({BraTS}) Challenge: Glioma Segmentation on Post-treatment {MRI}},
  archivePrefix = {arXiv},
  eprint        = {2405.18368},
  howpublished  = {arXiv:2405.18368},
  year          = {2024},
  url           = {https://arxiv.org/abs/2405.18368}
}

@incollection{chen2025cut,
  author        = {Chen, C. and Li, Z.},
  title         = {{Cut it here: Image segmentation for MRI: Methodologies, Challenges, and Applications}},
  booktitle     = {Machine Learning in MRI: From Methods to Clinical Translation},
  editor        = {Kuestner, T. and Huang, H. and Baumgartner, C. F. and Payabvash, S.},
  series        = {Advances in Magnetic Resonance Technology and Applications},
  volume        = {13},
  chapter       = {12},
  publisher     = {Academic Press},
  year          = {2025}
}

@article{rueckert2019,
  author        = {Rueckert, D. and Schnabel, J. A.},
  title         = {{Model-based and data-driven strategies in medical image computing}},
  journal       = {Proceedings of the IEEE},
  volume        = {108},
  number        = {1},
  pages         = {110--124},
  year          = {2019}
}

@article{pham2000,
  author        = {Pham, D. L. and Xu, C. and Prince, J. L.},
  title         = {{A survey of current methods in medical image segmentation}},
  journal       = {Annual Review of Biomedical Engineering},
  volume        = {2},
  number        = {3},
  pages         = {315--337},
  year          = {2000}
}

@article{otsu1979,
  author        = {Otsu, N.},
  title         = {{A threshold selection method from gray-level histograms}},
  journal       = {IEEE Transactions on Systems, Man, and Cybernetics},
  volume        = {9},
  number        = {1},
  pages         = {62--66},
  year          = {1979},
  doi           = {10.1109/TSMC.1979.4310076}
}

@article{xu1998,
  author        = {Xu, C. and Prince, J. L.},
  title         = {{Snakes, shapes, and gradient vector flow}},
  journal       = {IEEE Transactions on Image Processing},
  volume        = {7},
  number        = {3},
  pages         = {359--369},
  year          = {1998}
}

@article{boykov2001,
  author        = {Boykov, Y. and Veksler, O. and Zabih, R.},
  title         = {{Fast approximate energy minimization via graph cuts}},
  journal       = {IEEE Transactions on Pattern Analysis and Machine Intelligence},
  volume        = {23},
  number        = {11},
  pages         = {1222--1239},
  year          = {2001}
}

@article{castro2020,
  author        = {Castro, D. C. and Walker, I. and Glocker, B.},
  title         = {{Causality matters in medical imaging}},
  journal       = {Nature Communications},
  volume        = {11},
  number        = {1},
  pages         = {3673},
  year          = {2020},
  doi           = {10.1038/s41467-020-17478-w}
}

@inproceedings{madaan,
  author        = {Madaan, A. and others},
  title         = {{Self-Refine: Iterative Refinement with Self-Feedback}},
  booktitle     = {NeurIPS},
  year          = {2023},
  url           = {https://proceedings.neurips.cc/paper_files/paper/2023/hash/91edff07232fb1b55a505a9e9f6c0ff3-Abstract-Conference.html}
}

@inproceedings{huang,
  author        = {Huang, J. and others},
  title         = {{Large Language Models Cannot Self-Correct Reasoning Yet}},
  booktitle     = {ICLR},
  year          = {2024},
  url           = {https://openreview.net/forum?id=IkmD3fKBPQ}
}

@inproceedings{snell,
  author        = {Snell, C. and Lee, J. and Xu, K. and Kumar, A.},
  title         = {{Scaling LLM Test-Time Compute Optimally Can Be More Effective Than Scaling Model Parameters}},
  booktitle     = {ICLR},
  year          = {2025},
  url           = {https://arxiv.org/abs/2408.03314}
}

@misc{qian,
  author        = {Qian, X. and others},
  title         = {{Seg-RSI: Harness-Tool Co-Evolution for Reasoning Segmentation}},
  archivePrefix = {arXiv},
  eprint        = {2612.05647},
  howpublished  = {arXiv:2612.05647},
  year          = {2026},
  url           = {https://arxiv.org/abs/2612.05647}
}

@inproceedings{bercea2025nova,
  author    = {Bercea, Cosmin and Li, Jun and Raffler, Philipp and
               Riedel, Evamaria O. and Schmitzer, Lena and Kurz, Angela and
               Bitzer, Felix and Ro{\ss}m{\"u}ller, Paula and Canisius, Julian and
               Beyrle, Mirjam and Liu, Che and Bai, Wenjia and Kainz, Bernhard and
               Schnabel, Julia and Wiestler, Benedikt},
  title     = {{NOVA}: A Benchmark for Rare Anomaly Localization and
               Clinical Reasoning in Brain {MRI}},
  booktitle = {Advances in Neural Information Processing Systems},
  volume    = {38},
  year      = {2025},
  doi       = {10.52202/085713-3488}
}

@inproceedings{li2026brremark,
  author    = {Li, Shangkun and Xu, Jie and Guo, Yi and
               Li, Zeju and Wang, Yuanyuan},
  title     = {Enhancing Brain {MRI} Anomaly Detection and Reasoning
               with {ROI} Rethink and Synthetic Data},
  booktitle = {Medical Image Computing and Computer Assisted Intervention
               -- {MICCAI} 2026},
  series    = {Lecture Notes in Computer Science},
  volume    = {16885},
  pages     = {243--253},
  publisher = {Springer Nature Switzerland},
  year      = {2026},
  doi       = {10.1007/978-3-032-38091-3_24}
}
\end{document}